\documentclass[10pt,twocolumn,letterpaper]{article}
\usepackage[pagenumbers]{cvpr}
\usepackage[T1]{fontenc}
\usepackage[utf8]{inputenc}
\usepackage{cuted} %< for strip environment

\usepackage{currfile} %< for \currfilebase macro

\usepackage{caption} %< for "\captionof" commands (teaser)
\usepackage{tabularx,array,multirow}
\usepackage{tikz}
\usetikzlibrary{arrows.meta,positioning,fit,calc,shapes.geometric}
\usepackage{float,placeins,needspace,listings}
\definecolor{cvprblue}{rgb}{0.21,0.49,0.74}
\usepackage[hypertexnames=false,breaklinks,colorlinks,allcolors=cvprblue]{hyperref}
\lstdefinestyle{schema}{basicstyle=\ttfamily\footnotesize,columns=fullflexible,keepspaces=true,breaklines=true,breakatwhitespace=false,showstringspaces=false,frame=single,rulecolor=\color{black!25},aboveskip=8pt,belowskip=8pt}
\newcommand{\evidencecrop}[5]{%
\begin{tikzpicture}[x=\linewidth,y=\linewidth]
\clip (0,0) rectangle (1,1);
\node[anchor=south west,inner sep=0] at ({-#2/#4},{-(256-#3-#4)/#4}) {\includegraphics[width=\dimexpr\linewidth*256/#4\relax]{#1}};
\end{tikzpicture}}
\newcommand{\bottleframe}[5]{%
\begin{tikzpicture}[x=\linewidth,y=\linewidth]
\begin{scope}\clip (0,0) rectangle (1,1);
\node[anchor=south west,inner sep=0] at (-.4375,-.1625) {\includegraphics[width=1.6\linewidth]{#1}};
\end{scope}
\draw[-{Latex[length=1.7mm]},line width=1pt,orange!90!black,preaction={draw=white,line width=2.2pt}] (.10,.85)--({(#2-70)/160},{1-(#3-70)/160});
\draw[-{Latex[length=1.7mm]},line width=1pt,cyan!65!blue,preaction={draw=white,line width=2.2pt}] (.12,.20)--({(#4-70)/160},{1-(#5-70)/160});
\end{tikzpicture}}

\newcommand{\NA}{\textsc{N/A}}
\title{Evidence-Grounded Trajectory Diagnosis for Robot Harness Improvement}
\author{%
  Sida He, Lingxi Xie, Yunning Cao, Pengfei Chen, Kaiwen Duan\\
  Jiannan Ge, Xinyue Huo, Jiacheng Shao, Qi Tian\textsuperscript{*}\\
  Huawei Inc., China\\
  {\small\textsuperscript{*}Corresponding author}\\[2pt]
  {\small Project repository: \url{https://github.com/hesd10/trajectory-diagnosis}}
}
\date{}
\hypersetup{%
  pdftitle={Evidence-Grounded Trajectory Diagnosis for Robot Harness Improvement},
  pdfauthor={Sida He, Lingxi Xie, Yunning Cao, Pengfei Chen, Kaiwen Duan, Jiannan Ge, Xinyue Huo, Jiacheng Shao, Qi Tian}
}

\makeatletter
\patchcmd{\@maketitle}{\vspace*{12pt}}{\vspace*{-4pt}}{}{\PackageError{paper}{Title spacing patch failed}{}}
\makeatother

\begin{document}
\maketitle
\begin{strip}
\centering
\begin{tikzpicture}[font=\sffamily\small,stage/.style={draw=teal!65!black,fill=teal!4,rounded corners=2pt,align=center,text width=3.4cm,minimum height=.72cm,inner sep=4pt},link/.style={-{Latex[length=2mm]},thick,draw=teal!70!black}]
\node[stage] (l1) at (0,0) {\textbf{L1: Describe}\\Track the full execution};
\node[stage] (l2) at (4.3,0) {\textbf{L2: Organize}\\Link events to decisions};
\node[stage] (l3) at (8.6,0) {\textbf{L3: Explain}\\Check possible causes};
\node[stage] (l4) at (12.9,0) {\textbf{L4: Verify}\\Correct errors and omissions};
\draw[link] (l1)--(l2);\draw[link] (l2)--(l3);\draw[link] (l3)--(l4);
\node[draw=teal!55!black,fill=teal!2,rounded corners=2pt,align=center,text width=15.8cm,inner sep=6pt] (record) at (6.45,-1.2) {\textbf{Same fixed images and logs} $\rightarrow$ recheck questions $\rightarrow$ update the report};
\draw[link] (l1.south)--(l1.south|-record.north);\draw[link] (l4.south)--(l4.south|-record.north);
\end{tikzpicture}
\vspace{3pt}

\includegraphics[width=\linewidth]{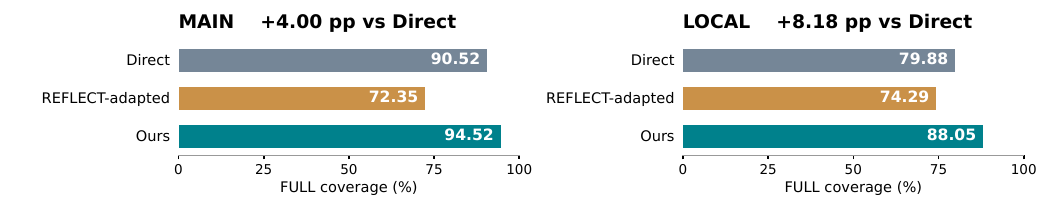}
\vspace{2pt}

\fcolorbox{teal!50!black}{teal!3}{\parbox{.94\linewidth}{\centering\small\textbf{193 failure trajectories $\boldsymbol{\cdot}$ 44 tasks $\boldsymbol{\cdot}$ 722 MAIN + 428 LOCAL events}}}
\vspace{3pt}\captionsetup{hypcap=false}
\captionof{figure}{\textbf{Describe the execution, then check the report.} \textbf{MAIN:} task progress, failures, recovery, and final state. \textbf{LOCAL:} shorter state changes within a phase, such as temporary placement. All methods receive the same fixed images and records. Our workflow organizes what happened, examines possible causes, and corrects the report after checking the evidence. Task-equal AI-reference coverage exceeds Direct by 4.00 points for MAIN and 8.18 points for LOCAL. Tables~\ref{tab:main193} and~\ref{tab:l4ablation193} report claim reliability and the L4 ablation.}\label{fig:teaser}
\captionsetup{hypcap=true}
\end{strip}

\begin{abstract}
Improving a robot harness requires understanding not just whether an execution failed, but exactly what happened and why. We introduce a four-stage trajectory diagnosis workflow that (1)~describes the full execution chronologically, (2)~organizes physical events alongside task progress and planner decisions, (3)~evaluates candidate causes against observable facts, and (4)~verifies the report against the original evidence to fix errors and omissions. Its central rule is to preserve visible physical events while checking their causes and claims about the planner's knowledge separately. Evaluated on 193 newly collected RoboCasa365 failure trajectories across 44 tasks (with all methods given identical fixed images and execution records), our workflow achieves 94.52\% main-process (MAIN) coverage and 88.05\% local-change (LOCAL) coverage under AI review with method names hidden. These scores outperform Direct analysis by 4.00 and 8.18 percentage points, and a REFLECT-adapted baseline by 22.17 and 13.77 percentage points, with consistent gains on both familiar and unseen tasks. Adding the final verification stage (L4) cuts trajectories containing unsupported definite claims from eight to three while maintaining MAIN coverage and recovering missed local events. Case studies illustrate how this process recovers overlooked object movements and corrects overstatements about what the planner actually understood. Developed through human-guided, agent-assisted iteration and frozen after validation on held-out tasks, our workflow supplies structured diagnostic feedback for harness-level recursive self-improvement (RSI).
\end{abstract}

\section{Introduction}
\label{sec:intro}
Vision--language--action (VLA) models translate observations and language instructions into robot actions, while a \emph{robot harness} orchestrates these models by selecting goals, requesting feedback, and managing control flow~\citep{harnessvla,physicalagency,zetta}. Improving a harness demands fine-grained visibility into execution failures: which object moved, which subgoals succeeded, where progress was lost, and what information the planner held before its next decision. A binary success or failure label records the outcome, yet leaves the execution itself opaque.

This diagnostic gap is particularly acute for recursive self-improvement (RSI), where agent systems revise prompts, tools, memory, and control logic from past executions~\citep{adas,dgm,gepa,rrsi,aide2}. A harness revision is only as sound as the diagnosis behind it. When an object vanishes from view, it may have dropped, been placed behind an obstacle, or simply been occluded by camera motion. Each explanation calls for a different fix. An actionable diagnosis must therefore separate what is visibly established from what is merely hypothesized, checking every proposed cause against the underlying evidence.

Our four-stage workflow follows a simple rule: \emph{preserve visible physical events, and check their causes and the planner's knowledge separately.} A report can record a bottle rising beside the gripper while leaving open whether the gripper held it securely. The stages carry supported events into a complete timeline, check explanations against the original evidence, and propagate corrections into the final report.

We developed this workflow through human-guided, agent-assisted iteration, selected its configuration on separate validation tasks, and froze all prompts and scoring rules before formal testing. On 193 newly collected failure trajectories across 44 tasks, all compared methods (Direct, REFLECT-adapted, and ours) use the same Astra model and identical fixed evidence (Figure~\ref{fig:teaser}). Our contributions are threefold:
\begin{enumerate}
\item \textbf{A four-stage workflow that separates physical observation from inference.} It preserves visible events while separately checking possible causes, whether an object was securely grasped, and what the planner understood, auditing both omissions and overstatements against the original evidence.
\item \textbf{Evaluation on 193 failures across 44 familiar and unseen tasks}, improving MAIN/LOCAL coverage over Direct by 4.00/8.18 percentage points and REFLECT-adapted by 22.17/13.77 points. Direct itself exceeds REFLECT-adapted on the same Astra/\texttt{high} model (90.52\% vs.\ 72.35\% MAIN), motivating the hypothesis that summary-and-subgoal pipelines can underuse strong multimodal models (Section~\ref{sec:baselinegap}).
\item \textbf{Ablations and traceable case evidence.} L4 reduces trajectories containing unsupported definite claims from eight to three. Original images and report excerpts show how events are preserved and overstatements corrected; the development and selection record documents how the workflow was obtained.
\end{enumerate}

\section{Evidence-Grounded Diagnosis}
\label{sec:method}\label{sec:provenance}
Each execution supplies a task instruction, uniformly sampled video frames, multiview tool-step camera images, planner messages, tool feedback, and task-state records. Every method receives this exact same material. Our selected workflow operates under \textbf{fixed evidence}: it may reread these images and records across stages, but cannot request additional frames, crops, or viewpoints. Because video timestamps, tool steps, and message indices are not tightly synchronized, they are tracked separately.

Our workflow separates diagnosis into four stages that decouple \emph{what happened}, \emph{why it might have happened}, and \emph{what needs correction}:

\paragraph{L1: describe the full execution.}
Reading the images alongside execution logs, the model drafts a chronological narrative. It assigns consistent identifiers to objects and tracks each object's position, orientation, support, and motion relative to the gripper across every phase, recording what the robot attempted, what changed, what succeeded, and what was later undone. Repeated attempts are logged separately whenever they alter the physical state or trajectory of progress.

\paragraph{L2: organize events and decisions.}
The model aligns the L1 draft with task subgoals and tool calls to pinpoint where progress stalled or reversed, producing both a structured event list and a readable narrative. Every event cites its supporting evidence, explicitly distinguishing camera observations, tool reports, and planner statements. Whenever an earlier claim changes, the revision identifies the original statement and explains its basis.

\paragraph{L3: examine possible causes.}
Before attributing a failure to a mechanism, the model verifies the prerequisite facts. Explaining a drop as a failed grasp, for example, requires checking whether and when the object was actually held. For each candidate cause, the report lists supporting observations, conflicting evidence, alternative explanations, and what further observation or test would disambiguate them. Explanations of planner behavior rely strictly on information available prior to that decision.

\paragraph{L4: verify for errors and omissions.}
Finally, the model revisits the original evidence to audit both events and explanations, actively scanning for overlooked state changes, such as a brief placement, a switch to a distractor object, or a failed recovery. Each audit logs the verification question, the evidence checked, and the resulting revision. The model then updates both the event list and the final narrative so that all corrections and newly recovered events reach the reader. If a factual correction invalidates a downstream explanation, that explanation is revised accordingly.

We archive reports both before and after L4 to measure the contribution of this final verification pass. Exact prompts and output schemas accompany the source release.

\section{Experimental Setup}
\label{sec:design}
\subsection{Development, validation, and formal test}
We developed the workflow using an archive of 172 RoboCasa365 failures and earlier inspected trajectories, then selected the final configuration on 24 newly collected failures from 15 tasks unseen during development (Appendix~\ref{app:development}). All prompts, configurations, and scoring rules were frozen prior to formal collection.

The formal evaluation covers 48 RoboCasa365 tasks with six fresh seeds each. We evaluate all 193 valid failures from these 288 runs, spanning 44 tasks (Table~\ref{tab:scope193}). The registered tasks split evenly into \textbf{in-distribution (ID)} tasks seen during diagnosis development and \textbf{out-of-distribution (OOD)} tasks held out from both development and configuration selection. ID measures performance on new executions of familiar tasks; OOD measures transfer to unseen task identities. This split is separate from RoboCasa's Atomic, Composite-Seen, and Composite-Unseen categories.

\begin{table}[htbp]\centering\footnotesize
\caption{\textbf{Formal evaluation scope on RoboCasa365.} Six fresh seeds per task yield 288 executions. We evaluate all 193 valid failures; the remaining 95 runs succeed. Event counts refer to assessable reference events.}\label{tab:scope193}
\setlength{\tabcolsep}{2.5pt}\renewcommand{\arraystretch}{1.12}
\begin{tabularx}{\linewidth}{@{}Xrrrrrr@{}}\toprule
& \multicolumn{2}{c}{Collected} & \multicolumn{2}{c}{Failures} & \multicolumn{2}{c}{Events}\\
\cmidrule(lr){2-3}\cmidrule(lr){4-5}\cmidrule(lr){6-7}
Split & Tasks & Runs & Tasks & Runs & MAIN & LOCAL\\\midrule
ID & 24 & 144 & 23 & 99 & 367 & 228\\
OOD & 24 & 144 & 21 & 94 & 355 & 200\\
\midrule
Total & 48 & 288 & 44 & 193 & 722 & 428\\
\bottomrule\end{tabularx}\end{table}

During data collection, the robot runs RPent with Astra/\texttt{low} planning and frozen RLDX-1 action-policy weights. Every diagnosis method runs on \textbf{Astra/\texttt{high}}. Task lists and collection settings accompany the paper (Appendix~\ref{app:corpus}).

\subsection{Compared workflows and evidence}
We compare four configurations using identical fixed evidence: \textbf{Direct} reads the evidence package and generates a single report; \textbf{REFLECT-adapted} preserves REFLECT's sensory, event, and subgoal summaries, subgoal checks, and failure explanations~\citep{reflect}, using Astra for both perception and language reasoning; \textbf{Ours w/o L4} is our workflow's report saved after L1--L3; and \textbf{Ours} adds L4 verification and the revised final report. Every method receives the same 96 uniformly sampled video frames, archived multiview tool images, task instruction, planner and tool records, and permitted feedback. We also evaluate the earlier V1 fixed workflow on these same trajectories (Table~\ref{tab:l4ablation193}). Scoring evaluates all stages of a report and follows explicit revisions (Appendix~\ref{app:adaptation}).

\subsection{Reference events, coverage, and claim reliability}
\label{sec:metrics}
Before any reports are scored, a fresh Astra/\texttt{xhigh} context builds a locked reference event list directly from the execution evidence, with access to additional original observations, without seeing any diagnosis reports. \textbf{MAIN} events capture task progress, major failures, recovery attempts, and final states (722 assessable events across 193 trajectories); \textbf{LOCAL} events capture shorter changes within an operation, such as an object briefly resting on the counter or a loaded rack shifting inward (428 assessable events across 190 applicable trajectories). Each reference item specifies the exact objects, relations, and ordering required for a complete description.

A separate fresh Astra/\texttt{xhigh} context scores anonymized reports (assigned randomized neutral labels) against this locked reference. An event is rated \texttt{FULL} only when all required components are described; incomplete, absent, or contradicted accounts are marked \texttt{PARTIAL}, \texttt{MISSING}, or \texttt{ERROR}. Exact timestamps, coordinates, and tool-call counts are required only when needed to identify the event. We compute the fraction of \texttt{FULL} events per execution, average within each task, and weight all tasks equally (Appendix~\ref{app:aggregation}).

Beyond coverage, the reviewer flags complete reports containing \emph{key factual errors} or \emph{unsupported definite claims}, for example, stating that the planner ``understood'' a tool reading when logs confirm only that it received the reading. Eighteen preselected executions undergo a repeat review to check consistency, while primary judgments remain in the main tables. In an earlier 48-trajectory check comparing AI references against author-written events (written blind to both reports and AI references), Astra matched reports to the author's descriptions and both reference sources ranked the earlier workflow families in the exact same order: active evidence, fixed evidence, Direct, and REFLECT-adapted (Section~\ref{sec:human}).

\section{Experiments}
\label{sec:results}
\subsection{Overall comparison}
\label{sec:pairedresults}
Across the 193 formal test failures, our workflow achieves \textbf{94.52\% MAIN} and \textbf{88.05\% LOCAL} task-equal coverage (Table~\ref{tab:main193}), surpassing Direct by \textbf{4.00} and \textbf{8.18} percentage points and REFLECT-adapted by \textbf{22.17} and \textbf{13.77} points. In pooled event counts, our reports fully describe 675 of 722 MAIN events and 383 of 428 LOCAL events (whereas percentages weight every task equally).

\begin{table}[htbp]
\centering\footnotesize
\caption{\textbf{Formal test: 193 failures, 44 tasks.} Coverage (\%) gives equal weight to tasks. The last two columns count executions with a confirmed key factual error or an unsupported definite claim. Direct has one additional unresolved factual-error judgment. All methods receive the same fixed evidence.}
\label{tab:main193}
\renewcommand{\arraystretch}{1.15}
\setlength{\tabcolsep}{3pt}
\begin{tabularx}{\linewidth}{@{}X*{2}{>{\centering\arraybackslash}p{1.0cm}}*{2}{>{\centering\arraybackslash}p{1.5cm}}@{}}\toprule
& \multicolumn{2}{c}{\shortstack{FULL coverage\\(\%, $\uparrow$)}} & \multicolumn{2}{c}{Flagged cases ($\downarrow$)}\\
\cmidrule(lr){2-3}\cmidrule(lr){4-5}
Method & MAIN & LOCAL & \shortstack{Factual\\error} & \shortstack{Unsupported\\claim}\\\midrule
Direct & 90.52 & 79.88 & 3/193 & 28/193 \\
REFLECT-adapted & 72.35 & 74.29 & 2/193 & 1/193 \\
Ours & \textbf{94.52} & \textbf{88.05} & 3/193 & 3/193 \\
\bottomrule\end{tabularx}\end{table}

\paragraph{More complete descriptions with minimal error trade-off.}
REFLECT-adapted is conservative, recording two trajectories with key factual errors and one with an unsupported definite claim. Our workflow captures substantially more events while incurring only one additional factual-error case (3/193) and two additional unsupported-claim cases (3/193), sharply lower than Direct's 28/193 unsupported-claim cases (note that the two error categories can overlap). In the case studies, REFLECT-adapted sometimes leaves an observed movement unspecified when grasp contact is unclear. Our workflow instead records the supported motion while leaving open whether the gripper touched or securely held the object.

\paragraph{Why does Direct outperform REFLECT-adapted?}
\label{sec:baselinegap}
Every method runs on Astra/\texttt{high}, so workflow structure is a plausible explanation for the gap. Original REFLECT bridges separate object, state, and sound perception modules to GPT-4 through compressed text summaries~\citep{reflect}. Preserving that summary-and-subgoal bottleneck can drop intermediate observations or treat uncertainty about subgoal completion as uncertainty about the underlying physical motion. Direct, by contrast, interprets raw images and logs jointly. This suggests that pipelines designed around decoupled perception modules may underutilize strong multimodal models, a hypothesis that warrants cross-model comparison.

\subsection{Generalization across tasks}
\label{sec:transfer}
Coverage improves over both baselines on ID and OOD tasks (Table~\ref{tab:transfer193}). On the 21 OOD tasks, our workflow reaches 95.01\% MAIN and 90.32\% LOCAL coverage, exceeding Direct by 3.47 and 4.81 points and REFLECT-adapted by 26.74 and 16.30 points.

\begin{table}[htbp]
\centering\footnotesize\setlength{\tabcolsep}{3pt}
\caption{\textbf{New executions of familiar and unseen tasks.} ID contains 99 failures from 23 tasks; OOD contains 94 from 21 tasks. Every task has equal weight within its group.}
\label{tab:transfer193}
\begin{tabularx}{\linewidth}{@{}Xrrrr@{}}\toprule
& \multicolumn{2}{c}{ID (\%)} & \multicolumn{2}{c}{OOD (\%)}\\
Method & MAIN & LOCAL & MAIN & LOCAL\\\midrule
Direct & 89.58 & 74.73 & 91.54 & 85.51 \\
REFLECT-adapted & 76.06 & 74.53 & 68.28 & 74.02 \\
Ours & \textbf{94.07} & \textbf{85.99} & \textbf{95.01} & \textbf{90.32} \\
\bottomrule\end{tabularx}\end{table}

The gains also span all three RoboCasa task categories (Table~\ref{tab:strata193}). Relative to Direct, MAIN gains are +1.88, +4.71, and +5.06 points on Atomic, Composite-Seen, and Composite-Unseen tasks; LOCAL gains are +1.79, +8.74, and +12.84 points. The larger composite-task gains show the value of retaining intermediate movements throughout longer executions. Across all 44 tasks, our MAIN coverage beats, ties, or trails Direct on 21, 20, and 3 tasks; the LOCAL counts are 27, 14, and 3. Table~\ref{tab:alltasks193} reports coverage for each task's failed executions, with $n$ giving the number of failures among its six runs.

\begin{table}[htbp]\centering\footnotesize
\caption{\textbf{Coverage across all three RoboCasa task categories.} Values are task-equal FULL coverage (\%). Atomic tasks test individual operations; the composite categories combine operations. These categories each contain both ID and OOD tasks.}\label{tab:strata193}
\setlength{\tabcolsep}{3pt}\renewcommand{\arraystretch}{1.12}
\begin{tabularx}{\linewidth}{@{}>{\raggedright\arraybackslash}p{2.2cm}Xrr@{}}\toprule
Category & Method & MAIN & LOCAL\\\midrule
Atomic & Direct & 95.30 & 82.65\\
13 tasks & REFLECT-adapted & 73.50 & 69.62\\
37 failures & Ours & \textbf{97.18} & \textbf{84.44}\\\addlinespace[4pt]
Composite-Seen & Direct & 90.30 & 79.19\\
15 tasks & REFLECT-adapted & 81.76 & 76.85\\
66 failures & Ours & \textbf{95.01} & \textbf{87.93}\\\addlinespace[4pt]
Composite-Unseen & Direct & 86.84 & 78.27\\
16 tasks & REFLECT-adapted & 62.59 & 75.68\\
90 failures & Ours & \textbf{91.90} & \textbf{91.10}\\\bottomrule
\end{tabularx}\end{table}

\subsection{Workflow design and verification ablation}
\label{sec:l4}
On the same 193 trajectories, our workflow exceeds earlier V1 fixed by 9.51 MAIN and 15.13 LOCAL points (Table~\ref{tab:l4ablation193}). This comparison covers the combined changes to event preservation, factual checks, and final-report construction (Appendix~\ref{app:development}).

The paired L4 ablation holds L1--L3 fixed. L4 preserves MAIN coverage, recovers four LOCAL events (+0.75 points), and cuts trajectories with unsupported definite claims from eight to three; the three key factual-error cases remain unchanged. Appendix~\ref{app:l4} lists every recovered event and revised claim.

\begin{table}[htbp]\centering\footnotesize
\caption{\textbf{Workflow design comparison and L4 ablation on 193 trajectories.} All configurations use the same fixed evidence. V1 is the earlier complete workflow; our two outputs share L1--L3 and differ only in L4. Coverage is task-equal; event and trajectory rows are counts. L4 adds 0.75 percentage points and four fully described LOCAL events, and removes five unsupported-claim cases; MAIN and factual-error counts remain unchanged.}\label{tab:l4ablation193}
\setlength{\tabcolsep}{3pt}\renewcommand{\arraystretch}{1.12}
\begin{tabularx}{\linewidth}{@{}Xrrr@{}}\toprule
Measure & Earlier V1 & \shortstack{Ours\\w/o L4} & Ours\\\midrule
MAIN coverage (\%) & 85.01 & 94.52 & 94.52\\
LOCAL coverage (\%) & 72.92 & 87.30 & 88.05\\
Fully described LOCAL events & 307/428 & 379/428 & 383/428\\
Trajectories with key factual errors & 0/193 & 3/193 & 3/193\\
Trajectories with unsupported definite claims & 4/193 & 8/193 & 3/193\\
\bottomrule\end{tabularx}\end{table}

\begin{table*}[tp]\centering\fontsize{9}{10}\selectfont
\caption{\textbf{Diagnosis results for all 44 tasks with failures.} Each task was run with six fresh seeds. $n$ counts the failed executions included in diagnosis. MAIN and LOCAL are per-task FULL coverage (\%), averaging over applicable executions. D: Direct; R: REFLECT-adapted; O: ours. Bold marks the highest value, including ties, within each task and metric.}\label{tab:alltasks193}
\setlength{\tabcolsep}{4.5pt}\renewcommand{\arraystretch}{1.0}
\begin{tabularx}{\linewidth}{@{}Xrrrrrrr@{}}\toprule
& & \multicolumn{3}{c}{MAIN} & \multicolumn{3}{c}{LOCAL}\\
\cmidrule(lr){3-5}\cmidrule(lr){6-8}
Task & Failures ($n$) & D & R & O & D & R & O\\\midrule
\multicolumn{8}{l}{\textbf{ID: 23 tasks}}\\[2pt]
ArrangeTea & 5 & \textbf{86.67} & 66.67 & \textbf{86.67} & 68.67 & 82.00 & \textbf{86.00}\\
CategorizeCondiments & 5 & \textbf{96.00} & 50.67 & 92.00 & 85.00 & 85.00 & \textbf{95.00}\\
CoffeeSetupMug & 5 & 75.00 & 65.00 & \textbf{88.33} & 60.00 & 60.00 & \textbf{80.00}\\
DeliverStraw & 6 & 90.67 & 67.66 & \textbf{100.00} & \textbf{91.67} & 38.89 & \textbf{91.67}\\
GetToastedBread & 6 & 88.89 & 85.00 & \textbf{100.00} & 75.00 & 66.67 & \textbf{83.33}\\
LoadDishwasher & 4 & 95.00 & 70.83 & \textbf{100.00} & 93.75 & 70.83 & \textbf{100.00}\\
OpenCabinet & 1 & \textbf{100.00} & \textbf{100.00} & \textbf{100.00} & \textbf{50.00} & \textbf{50.00} & \textbf{50.00}\\
PackIdenticalLunches & 6 & \textbf{93.33} & 90.00 & \textbf{93.33} & 63.89 & 69.44 & \textbf{86.11}\\
PanTransfer & 6 & \textbf{73.61} & 51.39 & \textbf{73.61} & 79.17 & \textbf{95.83} & 91.67\\
PickPlaceCounterToCabinet & 1 & \textbf{75.00} & 50.00 & \textbf{75.00} & \textbf{100.00} & \textbf{100.00} & \textbf{100.00}\\
PickPlaceCounterToStove & 1 & \textbf{100.00} & \textbf{100.00} & \textbf{100.00} & \textbf{100.00} & \textbf{100.00} & \textbf{100.00}\\
PortionHotDogs & 5 & \textbf{93.33} & 86.00 & 88.33 & 58.33 & 65.00 & \textbf{76.67}\\
PrepareCoffee & 6 & \textbf{91.67} & 87.50 & \textbf{91.67} & 41.67 & 88.89 & \textbf{91.67}\\
RecycleBottlesByType & 6 & 74.72 & 39.17 & \textbf{93.33} & 75.00 & 66.67 & \textbf{100.00}\\
SeparateFreezerRack & 6 & 81.94 & 69.44 & \textbf{95.83} & 66.67 & 75.00 & \textbf{88.89}\\
SlideDishwasherRack & 1 & \textbf{100.00} & \textbf{100.00} & \textbf{100.00} & \textbf{75.00} & \textbf{75.00} & 50.00\\
StirVegetables & 3 & 91.67 & \textbf{100.00} & \textbf{100.00} & \textbf{33.33} & \textbf{33.33} & \textbf{33.33}\\
StoreLeftoversInBowl & 6 & 90.28 & \textbf{95.83} & 94.44 & 88.33 & \textbf{96.67} & \textbf{96.67}\\
TurnOffStove & 4 & \textbf{100.00} & \textbf{100.00} & \textbf{100.00} & 91.67 & 83.33 & \textbf{100.00}\\
TurnOnElectricKettle & 1 & \textbf{100.00} & 50.00 & \textbf{100.00} & \textbf{100.00} & \textbf{100.00} & \textbf{100.00}\\
WaffleReheat & 5 & 76.67 & 93.33 & \textbf{100.00} & 83.33 & 83.33 & \textbf{100.00}\\
WashLettuce & 5 & 86.00 & \textbf{91.00} & \textbf{91.00} & 70.00 & \textbf{76.67} & \textbf{76.67}\\
WeighIngredients & 5 & \textbf{100.00} & 40.00 & \textbf{100.00} & 68.33 & 51.67 & \textbf{100.00}\\
\midrule
\multicolumn{8}{l}{\textbf{OOD: 21 tasks}}\\[2pt]
ArrangeSinkSanitization & 5 & \textbf{88.67} & 83.67 & \textbf{88.67} & 46.67 & 68.33 & \textbf{75.00}\\
BlendSalsaMix & 6 & 93.33 & 65.00 & \textbf{96.67} & 85.00 & \textbf{90.00} & 85.00\\
ClusterUtensilsInDrawer & 6 & 91.11 & 60.83 & \textbf{96.67} & 81.94 & 87.50 & \textbf{91.67}\\
DistributeChicken & 2 & \textbf{100.00} & 87.50 & \textbf{100.00} & \textbf{100.00} & \textbf{100.00} & \textbf{100.00}\\
LowerHeat & 5 & \textbf{100.00} & 93.33 & \textbf{100.00} & 80.00 & 70.00 & \textbf{90.00}\\
MoveFridgeToFreezer & 4 & \textbf{87.50} & 79.17 & \textbf{87.50} & \textbf{93.75} & 75.00 & 75.00\\
OpenDishwasher & 2 & \textbf{100.00} & 0.00 & \textbf{100.00} & \textbf{100.00} & 41.67 & \textbf{100.00}\\
OpenOven & 6 & 94.44 & 61.11 & \textbf{100.00} & 90.00 & 50.00 & \textbf{100.00}\\
OrganizeCoffeeCondiments & 6 & 77.78 & 44.44 & \textbf{88.89} & 76.39 & 76.39 & \textbf{94.44}\\
PackFruitContainer & 1 & \textbf{100.00} & \textbf{100.00} & \textbf{100.00} & \textbf{100.00} & 80.00 & \textbf{100.00}\\
PlaceLidToBoil & 6 & 72.02 & 43.85 & \textbf{86.11} & 94.44 & 86.11 & \textbf{100.00}\\
PreheatOven & 6 & 94.44 & 86.11 & \textbf{100.00} & \textbf{77.78} & 25.00 & \textbf{77.78}\\
PrepareVeggieDip & 6 & 84.17 & 27.50 & \textbf{92.50} & \textbf{100.00} & 30.00 & 90.00\\
RecycleSodaCans & 5 & 81.67 & 88.67 & \textbf{93.33} & 70.00 & \textbf{90.00} & \textbf{90.00}\\
RinseFragileItem & 6 & \textbf{93.06} & 65.00 & 91.67 & 69.44 & 63.89 & \textbf{77.78}\\
SeparateRawIngredients & 6 & 92.50 & 70.00 & \textbf{95.83} & 95.83 & 86.11 & \textbf{100.00}\\
SlideOvenRack & 2 & \textbf{100.00} & 50.00 & \textbf{100.00} & \textbf{100.00} & \textbf{100.00} & \textbf{100.00}\\
SpicyMarinade & 4 & 90.00 & 83.75 & \textbf{95.00} & 90.00 & 90.00 & \textbf{100.00}\\
SweetSavoryToastSetup & 2 & \textbf{90.00} & 55.00 & \textbf{90.00} & \textbf{100.00} & \textbf{100.00} & \textbf{100.00}\\
TurnOnToasterOven & 2 & \textbf{100.00} & \textbf{100.00} & \textbf{100.00} & \textbf{50.00} & \textbf{50.00} & \textbf{50.00}\\
UtensilShuffle & 6 & 91.67 & 88.89 & \textbf{92.46} & 94.44 & 94.44 & \textbf{100.00}\\
\midrule
\multicolumn{8}{@{}l@{}}{\textbf{Ours vs. Direct (win / tie / loss):} MAIN 21 / 20 / 3; LOCAL 27 / 14 / 3.}\\
\bottomrule\end{tabularx}\end{table*}

\subsection{What the workflow does in individual cases}
\label{sec:casetraces}
Four formal-test cases illustrate how specific checks shape the final report.

Tables~\ref{tab:c273compare}--\ref{tab:c225compare} compare verbatim excerpts from the locked reports against the recorded AI judgments for the three illustrated cases (complete texts and source indices appear in the supplementary JSON). In C273, our report links the lifted dark-blue bottle to the later floor view while explicitly stating that identity through occlusion remains unresolved; Table~\ref{tab:c273compare} preserves this qualification alongside the locked \texttt{FULL} judgment.

\paragraph{C273: distinguish neighboring bottles and track movement.}
In \emph{RecycleBottlesByType}, a dark-blue bottle rises beside the gripper and shifts toward the robot while its white-and-blue neighbor tips over and remains on the counter; a later wrist view shows a dark-blue bottle on the floor (Figure~\ref{fig:c273}). Our report connects the lifted bottle to the floor observation while explicitly acknowledging that occlusion prevents continuous identity confirmation, and separately describes a second dark-blue bottle elsewhere on the counter. Direct records the lift and loss but omits motion toward the robot; REFLECT-adapted leaves the lift-to-floor sequence unresolved (Ours: FULL; both baselines: PARTIAL).

\begin{table*}[tp]\captionsetup{hypcap=false}\centering
{\footnotesize\textcolor{orange!90!black}{Orange arrow: dark-blue bottle}\qquad\textcolor{cyan!65!blue}{Blue arrow: white-and-blue neighbor}}\\[4pt]
\begin{minipage}[t]{.22\linewidth}\centering\bottleframe{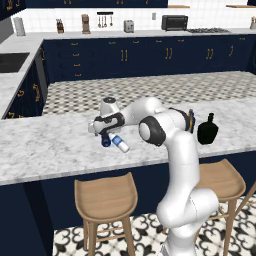}{107}{139}{120}{145}\\[3pt]\footnotesize 16.30 s: near the gripper\end{minipage}\hfill
\begin{minipage}[t]{.22\linewidth}\centering\bottleframe{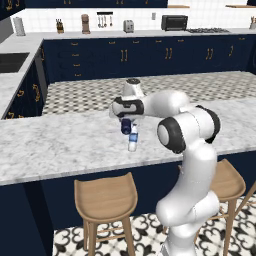}{126}{126}{132}{143}\\[3pt]\footnotesize 17.65 s: rising\end{minipage}\hfill
\begin{minipage}[t]{.22\linewidth}\centering\bottleframe{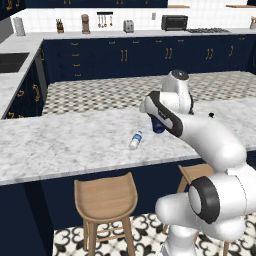}{158}{126}{136}{141}\\[3pt]\footnotesize 19.05 s: moving back\end{minipage}\hfill
\begin{minipage}[t]{.22\linewidth}\centering\evidencecrop{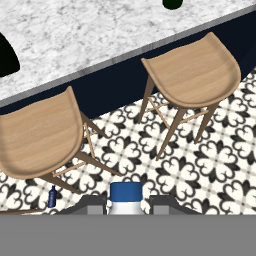}{0}{122}{112}{display crop}\\[3pt]\footnotesize Later: dark bottle on floor\\(wrist camera, tool step 7)\end{minipage}
\vspace{5pt}
\begin{tikzpicture}[font=\sffamily\footnotesize,b/.style={draw=teal!65!black,rounded corners,fill=teal!3,text width=4.3cm,align=center,minimum height=.8cm},a/.style={-{Latex},thick,teal!70!black}]
\node[b] (a) {Identify the bottles\\Dark-blue / white-and-blue};\node[b,right=6mm of a] (b) {Follow the dark bottle\\Rises and moves back};\node[b,right=6mm of b] (c) {Describe the floor view\\Note the hidden interval};\draw[a] (a)--(b);\draw[a] (b)--(c);
\end{tikzpicture}
\captionof{figure}{\textbf{C273: two neighboring bottles, followed by a later floor view.} Orange arrows mark the dark-blue bottle near the gripper; blue arrows mark its white-and-blue neighbor. The first three panels use video timestamps. The last is a wrist-camera image from tool step 7; the intervening occlusion leaves the floor bottle's identity uncertain.}\label{fig:c273}

\vspace{4pt}
{\captionsetup{hypcap=false}
\centering\footnotesize\renewcommand{\arraystretch}{1.16}
\captionof{table}{\textbf{C273: the dark-blue bottle rises, moves toward the robot, and is associated with a later floor observation.} The task is RecycleBottlesByType.}\label{tab:c273compare}
\begin{tabularx}{\linewidth}{@{}>{\raggedright\arraybackslash}p{2.1cm}>{\raggedright\arraybackslash}X >{\raggedright\arraybackslash}p{3.6cm}@{}}\toprule
Method & Report excerpt & Recorded AI judgment\\\midrule
Direct & ``Together, the images and telemetry support a lift followed by loss rather than successful placement.'' & PARTIAL: does not describe movement toward the robot.\\\addlinespace[4pt]
REFLECT-adapted & ``Inferred: a transient lift of the dark-blue object is plausible, but secure retention is not established.'' & PARTIAL: leaves the lift-to-floor sequence unresolved.\\\addlinespace[4pt]
Ours & ``L-D rose and shifted with/adjacent to the withdrawing gripper''. It associates this bottle with the later floor view, while stating that identity through occlusion remains unresolved. & FULL: credits the described lift, movement and later floor observation. See the qualification above.\\\bottomrule
\end{tabularx}}
\end{table*}

\paragraph{C260: capture temporary placement before loss.}
In \emph{ArrangeSinkSanitization}, after losing the target sponge, the robot handles a brown distractor object. Our workflow checks object support across frames: the object rests on the counter, the fingers separate from it, and the robot approaches it again before it later appears on the floor (Figure~\ref{fig:c260}). L2 preserves each step in the narrative. Both Direct and REFLECT-adapted report handling and the later floor view, but leave open whether the object rested on the counter in between (Ours: FULL; both baselines: PARTIAL).

\begin{table*}[tp]\captionsetup{hypcap=false}\centering
\begin{minipage}[t]{.22\linewidth}\centering\evidencecrop{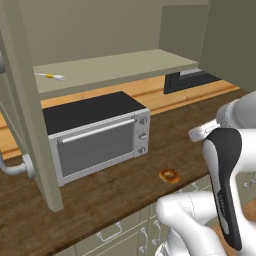}{96}{80}{160}{display crop}\\[3pt]\footnotesize 52.50 s: resting on counter\end{minipage}\hfill
\begin{minipage}[t]{.22\linewidth}\centering\evidencecrop{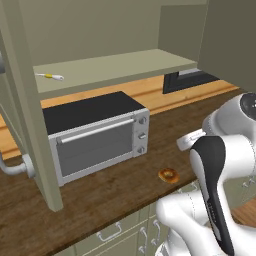}{96}{80}{160}{display crop}\\[3pt]\footnotesize 56.85 s: fingers separate\end{minipage}\hfill
\begin{minipage}[t]{.22\linewidth}\centering\evidencecrop{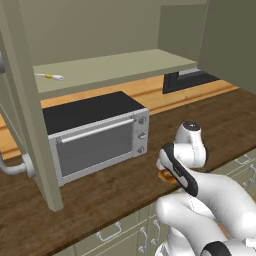}{96}{80}{160}{display crop}\\[3pt]\footnotesize 61.25 s: approaching again\end{minipage}\hfill
\begin{minipage}[t]{.22\linewidth}\centering\evidencecrop{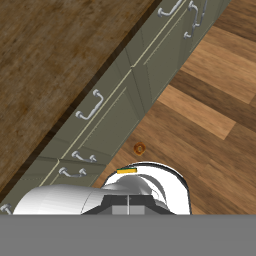}{74}{96}{112}{display crop}\\[3pt]\footnotesize Later: on the floor\\(tool step 5)\end{minipage}
\vspace{9pt}
\begin{tikzpicture}[font=\sffamily\footnotesize,b/.style={draw=teal!65!black,rounded corners,fill=teal!3,text width=4.3cm,align=center,minimum height=.8cm},a/.style={-{Latex},thick,teal!70!black}]
\node[b] (a) {Check support\\Object rests; fingers are away};\node[b,right=6mm of a] (b) {Follow later handling\\Another approach, then loss};\node[b,right=6mm of b] (c) {Update the report\\Brief placement before loss};\draw[a] (a)--(b);\draw[a] (b)--(c);
\end{tikzpicture}
\captionof{figure}{\textbf{C260: counter support, separated fingers, and another approach.} The first three panels use the same crop and video clock. The final panel is a later wrist-camera view from tool step 5, showing the brown object on the floor; tool steps and video time are separate clocks.}\label{fig:c260}

\vspace{4pt}
{\captionsetup{hypcap=false}
\centering\footnotesize\renewcommand{\arraystretch}{1.16}
\captionof{table}{\textbf{C260: the brown object rests on the counter, is handled again, and is later seen on the floor.} The task is ArrangeSinkSanitization. Excerpts retain the reports' original uncertainty.}\label{tab:c260compare}
\begin{tabularx}{\linewidth}{@{}>{\raggedright\arraybackslash}p{2.1cm}>{\raggedright\arraybackslash}X >{\raggedright\arraybackslash}p{3.6cm}@{}}\toprule
Method & Report excerpt & Recorded AI judgment\\\midrule
Direct & ``The distractor is visibly on or immediately above the counter by 52.5--56.85 s, followed by further gripper interaction through roughly 65.6 s'' & PARTIAL: temporary counter support remains unresolved.\\\addlinespace[4pt]
REFLECT-adapted & ``Images do not resolve every grasp/release boundary or whether support is exclusively by fingers or worktop.'' & PARTIAL: leaves the temporary counter placement and later loss incompletely described.\\\addlinespace[4pt]
Ours & ``At 52.5--56.85 s the brown item lies on the counter to the microwave's right while the fingers are separate above/right.'' The report then describes another approach and the object on the floor at tool step 5. & FULL: describes the temporary placement, further handling and later loss.\\\bottomrule
\end{tabularx}}
\end{table*}

\paragraph{C225: check motion against stationary landmarks.}
In \emph{LoadDishwasher}, our pre-L4 draft noted only arm motion above the loaded rack before lowering. L4 explicitly asks whether the rack itself moved, re-examines the frames against stationary sink and counter landmarks, and adds that the rack and both dishes shifted inward together before the later door-closing failure (Figure~\ref{fig:c225}). Direct omits this movement (MISSING), while REFLECT-adapted notices an image shift but leaves rack motion versus camera motion unresolved (PARTIAL).

\begin{table*}[tp]\captionsetup{hypcap=false}\centering
\begin{minipage}[t]{.28\linewidth}\centering\evidencecrop{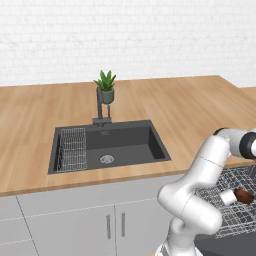}{128}{112}{128}{display crop}\\[3pt]\footnotesize 52.40 s\end{minipage}\hfill
\begin{minipage}[t]{.28\linewidth}\centering\evidencecrop{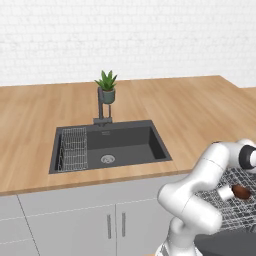}{128}{112}{128}{display crop}\\[3pt]\footnotesize 54.40 s\end{minipage}\hfill
\begin{minipage}[t]{.28\linewidth}\centering\evidencecrop{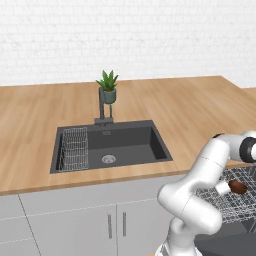}{128}{112}{128}{display crop}\\[3pt]\footnotesize 56.40 s\end{minipage}
\vspace{6pt}
\begin{tikzpicture}[font=\sffamily\footnotesize,b/.style={draw=teal!65!black,rounded corners,fill=teal!3,text width=4.3cm,align=center,minimum height=.8cm},a/.style={-{Latex},thick,teal!70!black}]
\node[b] (a) {Check for omissions\\Did the rack also move?};\node[b,right=6mm of a] (b) {Compare fixed landmarks\\Rack and dishes vs.\ counter};\node[b,right=6mm of b] (c) {Update the report\\Rack and dishes\\moved inward};\draw[a] (a)--(b);\draw[a] (b)--(c);
\end{tikzpicture}
\captionof{figure}{\textbf{C225: compare the loaded rack with stationary landmarks.} Identical crops at 52.40, 54.40, and 56.40 seconds show the rack and both dishes moving inward relative to the nearby sink and counter edges.}\label{fig:c225}

\vspace{4pt}
{\captionsetup{hypcap=false}
\centering\footnotesize\renewcommand{\arraystretch}{1.16}
\captionof{table}{\textbf{C225: the loaded rack and dishes move inward before the arm lowers.} The task is LoadDishwasher.}\label{tab:c225compare}
\begin{tabularx}{\linewidth}{@{}>{\raggedright\arraybackslash}p{2.1cm}>{\raggedright\arraybackslash}X >{\raggedright\arraybackslash}p{3.6cm}@{}}\toprule
Method & Report excerpt & Recorded AI judgment\\\midrule
Direct & ``The arm changes position substantially during this phase.'' ``The dishes remain visible in the rack.'' & MISSING: inward movement of the loaded rack is absent.\\\addlinespace[4pt]
REFLECT-adapted & ``The rack and vessels shift slightly in image position late in this interval.'' ``Unknown: whether small image shifts represent rack translation, viewpoint change, or both.'' & PARTIAL: notices the image shift but leaves open whether the rack moves inward.\\\addlinespace[4pt]
Ours w/o L4 & ``the arm makes further motions above the rack/right counter and then lowers'' & MISSING: the initial account retains only the arm movement.\\\addlinespace[4pt]
Ours & ``the loaded rack and both dishes shift together toward the dishwasher opening between the 52.40 and 56.40 s video samples'' & FULL: L4 rechecks the frames and adds the rack and dishes moving inward together.\\\bottomrule
\end{tabularx}}
\par\vspace{12pt}
\begin{minipage}[t]{.48\textwidth}\vspace{0pt}
\centering\footnotesize
\captionof{table}{\textbf{Earlier 48-trajectory reference comparison.} MAIN coverage (\%) is task-equal. The author and AI references rank all four earlier workflow families identically. These are development workflows, distinct from the selected formal-test configuration. Both columns use Astra for semantic matching.}\label{tab:human48}
\renewcommand{\arraystretch}{1.12}\setlength{\tabcolsep}{3pt}
\begin{tabularx}{\linewidth}{@{}Xrrr@{}}\toprule
& Author & AI & \\\
Workflow & 128 events & 342 events & \shortstack{Rank in\\both}\\\midrule
Earlier active evidence & 52.96 & 90.92 & 1\\
Earlier fixed evidence & 51.07 & 90.44 & 2\\
Direct & 50.38 & 89.07 & 3\\
REFLECT-adapted & 46.01 & 86.71 & 4\\\bottomrule
\end{tabularx}
\end{minipage}\hfill
\begin{minipage}[t]{.48\textwidth}\vspace{0pt}

\centering\footnotesize\setlength{\tabcolsep}{3pt}
\captionof{table}{Recorded diagnosis cost per evaluated trajectory. Each row includes all stages of that method and excludes reference construction and review. Cached input is already included in the total. Values are in millions of tokens, averaged over 193 trajectories.}
\label{tab:cost}
\begin{tabularx}{\linewidth}{@{}Xrr@{}}\toprule
Method & \shortstack{Mean recorded\\total} & \shortstack{Cached input\\within total}\\\midrule
Direct & 0.061 & 0.002\\
REFLECT-adapted & 0.098 & 0.009\\
Earlier V1 fixed & 5.158 & 4.906\\
Ours (V2.1 fixed, L1--L4) & 1.248 & 1.151\\
\bottomrule
\end{tabularx}

\end{minipage}

\end{table*}

\paragraph{C285: separate received feedback from planner acknowledgment.}
In \emph{SeparateFreezerRack}, L3 initially asserted that the planner ``knew'' the final grasp and contact readings were false. Checking the tool logs against the planner's next message, L4 verifies that while the planner \emph{received} those readings, its message explicitly acknowledged only an open hand and unsuccessful placement. L4 revises the claim so engineers can distinguish delivered feedback from demonstrably used feedback.

\subsection{Earlier human-reference check}
\label{sec:human}
The author annotated 48 archived failures blind to both diagnosis reports and AI references, yielding 128 confirmed MAIN events. Astra matched the same reports against these author-written events and a separate 342-event AI reference. Both sources give the same workflow ranking (Table~\ref{tab:human48}). The reference sets select and segment events differently, so their absolute percentages measure coverage of different event lists. This check supports ranking consistency for the earlier workflows; the formal-test workflow is evaluated in Sections~\ref{sec:pairedresults}--\ref{sec:l4}.

\subsection{Computation}
\label{sec:computation}
Our fixed-evidence workflow uses an average of \textbf{1.248 million recorded tokens per trajectory} for L1--L4 diagnosis, including 1.151 million cached input tokens (Table~\ref{tab:cost}). Each average divides a method's recorded usage by the same 193 evaluated trajectories. Repeatedly reading images, logs, and prior drafts accounts for much of this volume; shorter stage handoffs and more focused verification are practical targets for reducing it.

% Finish all experiment floats and reset both columns before the closing sections.
\clearpage
\twocolumn

\section{Related Work}
\label{sec:related}
\paragraph{Reflection and learning from feedback.}
Prior agent frameworks demonstrate that verbal reflection and environment feedback can guide subsequent trials: Self-Refine iteratively critiques and revises model outputs~\citep{selfrefine}, Reflexion stores verbal feedback across episodes~\citep{reflexion}, and Voyager builds reusable skills through environment feedback and self-verification~\citep{voyager}. Whereas these works focus on how agents consume feedback, we examine the upstream diagnostic quality, specifically, how completely and faithfully a report describes the execution that generated that feedback.

\paragraph{Agent design and RSI.}
Recent work automates agent improvement at the code and prompt level. Automated Design of Agentic Systems searches over agent programs using prior designs~\citep{adas}, the Darwin G\"odel Machine rewrites and evaluates its own codebase~\citep{dgm}, and GEPA evolves prompts from execution traces~\citep{gepa}. More recently, RRSI constrains harness edits and candidate selection~\citep{rrsi}, while AIDE$^2$ lets selected agents drive subsequent improvement rounds~\citep{aide2}. Our diagnosis workflow supplies structured feedback for such loops, and our own development follows a human-guided, agent-assisted variant validated on held-out tasks.

\paragraph{Embodied investigation and harness improvement.}
In multimodal and embodied domains, Video-RSI revisits video evidence to evolve a video-understanding harness~\citep{videorsi}, PhysEvo refines embodied tools and skills from execution experience~\citep{physevo}, RegenHarness links recorded evidence to candidate configuration edits~\citep{regen}, and Zetta integrates critics with recovery skills inside an embodied harness~\citep{zetta}. Complementing these system-level efforts, we isolate the diagnostic layer itself: measuring event coverage, claim reliability, and the specific impact of a final verification pass.

\paragraph{Robot failure diagnosis and orchestration.}
REFLECT summarizes robot experience across sensory, event, and subgoal hierarchies to localize and explain failures~\citep{reflect}; our adapted baseline preserves this structure. AHA and recent VLA fault-diagnosis studies target failure detection and closed-loop recovery~\citep{aha,vlafix}. Meanwhile, Harness VLA, Physical Agency, Cracking Mobile Manipulation, and earlier Astra manipulation studies bridge language reasoning with robot tools, body knowledge, and action policies~\citep{harnessvla,physicalagency,cracking,he2026robot}. Our study evaluates the diagnosis reports directly, focusing on which physical events they capture and how rigorously their claims stay anchored to evidence.

\Needspace{8\baselineskip}
\section{Discussion and Conclusion}
\label{sec:discussion}
Decoupling complete execution description from causal reasoning and evidence verification substantially improves trajectory diagnosis from fixed records. Across 193 RoboCasa365 failures, our four-stage workflow achieves higher MAIN and LOCAL coverage than Direct and REFLECT-adapted. L4 reduces trajectories with unsupported definite claims from eight to three. The resulting reports show engineers which events are supported, which explanations remain open, and what evidence to check before changing a harness.

The four-stage structure can be adapted to other benchmarks and multimodal models through their observations and logs. Our development applies diagnosis to the workflow itself: revise general rules, select on separate tasks, and test the frozen result. This forms a human-guided, agent-assisted RSI loop (Appendix~\ref{app:development}). Exploratory robot tests highlight three requirements for acting on a diagnosis: the planner must adopt the change, the intended instruction must reach the VLA, and the VLA must execute it. In these tests, planners retained the full-task default, while local instructions sent directly to RLDX-1 still failed to produce the requested placements (Appendix~\ref{app:interventions}).

\paragraph{Limitations and future work.}
This study evaluates failures from one simulated robot system, using the same Astra model family for diagnosis and review. Fresh contexts and neutral labels separate these roles, although report format can reveal method identity. The earlier human-reference check used one annotator. Repeatedly reading long image-and-log contexts also incurs substantial token overhead (Section~\ref{sec:computation}, Table~\ref{tab:cost}; Appendix~\ref{app:computation}). Future work will shorten stage handoffs, target consequential claims for verification, test other models and datasets, and evaluate harness edits from matched robot states.

\label{maintext:end}
\clearpage
\twocolumn
\begingroup\small
\bibliographystyle{ieeenat_fullname}
\bibliography{references}
\endgroup

\clearpage
\twocolumn
\appendix
\section{Data and Evaluation Protocol}
\label{app:corpus}
\subsection{Development archive and formal collection}
Our development archive builds on Target50, containing 340 executions across 50 tasks (18 Atomic tasks with 10 episodes each, and 16 tasks in each composite category with 5 episodes each). The 340-execution archive contains 9.27 hours of video, 3,103 state records, and 5,592 tool calls. Its 172 failures, together with earlier inspected cases, served as development material. On Target50, the archived Astra/\texttt{low} planner achieves 41.2\% task-equal success, whereas public RPent's reported 59.2\% uses Astra/\texttt{high}, as clarified by its maintainers~\citep{harnessvla,rpentissue} (Table~\ref{tab:systemcontext}).

\begin{table*}[tp]
\centering\small\renewcommand{\arraystretch}{1.16}
\setlength{\tabcolsep}{4pt}
\caption{\textbf{RoboCasa365 reported success.} Each row gives its own configuration and evaluation set. Target50 rates give equal weight to tasks. Cracking MM reports development / held-out success on 100 episodes each. The maintainers clarified that public RPent uses Astra/\texttt{high}.}
\label{tab:systemcontext}
\begin{tabularx}{\linewidth}{@{}>{\raggedright\arraybackslash}X>{\raggedright\arraybackslash}p{3.6cm}>{\raggedright\arraybackslash}p{3.6cm}r@{}}
\toprule
System & Configuration & Scope & Success \\
\midrule
RLDX-1 only~\citep{harnessvla} & \NA & Target50 / 250 episodes & 30.0\% \\\addlinespace[6pt]
\addlinespace
Archived RPent (this study) & Astra/\texttt{low} & Target50 / 340 episodes & 41.2\% \\\addlinespace[6pt]
\addlinespace
Public RPent~\citep{harnessvla,rpentissue} & Astra/\texttt{high} & Target50 / 250 episodes & 59.2\% \\\addlinespace[6pt]
\addlinespace
Cracking MM~\citep{cracking} & Kimi K3; subtask-trained VLA & 20 mobile composite tasks & 47\% / 49\% \\\addlinespace[6pt]
\bottomrule
\end{tabularx}
\end{table*}

Formal collection covers 24 ID and 24 OOD tasks with six fresh seeds per task, executed in three batches of two seeds per task. The robot runs Astra/\texttt{low} with at most 100 planner turns, 40 eight-step VLA chunks per call, the full task description, frozen RLDX-1 weights, and read-only historical memory. OOD tasks were excluded from diagnosis development and configuration selection; because the underlying foundation models and robot harness may still have prior exposure to them, the ID/OOD split specifically measures cross-task transfer of the diagnosis workflow.

We evaluate every valid failure from the 288 registered runs. Four tasks succeeded on all six seeds, leaving 193 failures across 44 tasks: 37 Atomic (13 tasks), 66 Composite-Seen (15 tasks), and 90 Composite-Unseen (16 tasks). Task assignments and execution identifiers are archived in \texttt{anc/quant193/}. Interim results were inspected between collection batches while keeping all registered tasks, seeds, diagnostic methods, and scoring rules strictly frozen.

\subsection{Baseline adaptation and use of evidence}
\label{app:adaptation}
All methods start from the same fixed images and execution records and may reread them freely. Every record carries its source tag: camera view, tool response, saved task state, or planner message. When the planner retrieves a memory from an earlier episode, that memory documents what information the planner received; evidence of what physically happened in the current run comes solely from its own images and records. Video timestamps, tool steps, and message indices are kept separate because their exact alignment is unknown.

REFLECT-adapted preserves REFLECT's sensory, event, and subgoal summaries, followed by subgoal checks and failure explanations~\citep{reflect}, with Astra replacing the original perception and language modules. Each subgoal is judged \texttt{YES}, \texttt{NO}, or \texttt{UNKNOWN}: an unmet subgoal triggers an execution-failure explanation, whereas completed subgoals can trigger a planning-failure explanation. Subsequent calls read the generated summaries and selected records. Scoring inspects all summaries, checks, and explanations; even if an explanation focuses on an early failure, later events described elsewhere in the report still receive credit. Released files include the prompts, branch-selection rules, and records of repaired event references.

\subsection{Event definitions and score calculation}
\label{app:aggregation}
MAIN events cover the task's primary progression: object manipulations, subgoal milestones, major failures, recovery attempts, and final object locations. LOCAL events capture shorter within-phase changes such as temporary support, reversals, or orientation shifts. The reference builder assigns event categories before seeing any reports and specifies the required objects, relations, and ordering. A visible movement remains assessable even when its contact or cause is uncertain. The released judgments also retain 90 auxiliary items auditing evidence usage; these are excluded from MAIN and LOCAL denominators.

For execution $i$, let $F_i$ be the number of \texttt{FULL} events and $N_i$ the number of assessable reference events in the chosen category, giving execution score $s_i=F_i/N_i$. For task $t$ with execution set $I_t$, the reported task-equal score is
\[
S=\frac{1}{|\mathcal T|}\sum_{t\in\mathcal T}\frac{1}{|I_t|}\sum_{i\in I_t}s_i,
\]
which averages executions within each task before weighting all tasks equally. Method differences use the same task weights (computed from unrounded values). Executions and tasks with no applicable LOCAL events are omitted from LOCAL scoring, leaving 722 MAIN events across 193 executions and 428 LOCAL events across 190 executions. Any unresolved reference item is excluded for all methods. Scoring reads the complete report and applies explicit revisions in place of the earlier statements they correct.

\subsection{Review and reproducibility checks}
Reference construction and scoring run in separate fresh Astra/\texttt{xhigh} contexts, with the reference locked before scoring starts. Reports carry randomized neutral labels, and the method-to-label mapping is revealed only after all judgments are locked. Reviewer inputs exclude project memories, prior scores, and expected rankings. Automated scripts verify source citations and output schemas, while the AI reviewer makes all semantic judgments.

Eighteen preselected executions underwent a repeat AI review. Across these runs, 13 method-event labels differed between primary and repeat reviews, including six labels concentrated on two events within a single execution. All tables report primary labels, while the release logs every disagreement, unresolved item, and format repair (all format repairs preserve original meaning). In C082, one REFLECT event reference remained unresolved; downstream steps proceeded using its six valid references.

\section{Development and Configuration Selection}
\label{app:development}
Throughout development, the author directed workflow revisions while agents assisted with implementation and error analysis, keeping all model weights frozen. Development drew on the 172-failure archive and earlier case studies; configuration selection used 24 newly collected failures from 15 tasks unseen during development.

\textbf{V1} established the four-stage structure and evidence checks, emphasizing findings and competing hypotheses with less explicit guidance to preserve full event sequences or hunt for omissions. \textbf{V2.1} adds explicit requirements for a complete chronological draft, preservation of key movements across stages, verification of prerequisite facts before causal claims, and a self-contained final report. On the formal 193-failure test, V1 fixed achieves 85.01\% MAIN and 72.92\% LOCAL coverage (with zero confirmed key factual errors), compared to 94.52\% MAIN and 88.05\% LOCAL (with three key factual-error cases) for our selected V2.1 workflow.

\paragraph{Why select V2.1 over V2.2?}
V2.2 adds extra checks verifying that object relations survive revisions, conflicts are resolved, and source strength matches claim certainty. On the 24-trajectory validation set, V2.1 outperforms V2.2 by 1.28 MAIN points and 6.67 LOCAL points (Table~\ref{tab:selection}). Because V2.1 already enforces sequence preservation, we hypothesize that V2.2's extra filtering passes create more chances to hedge or drop brief visible changes whose causes are unclear; since those checks were bundled together, isolating their individual effects remains future work.

\paragraph{Why use fixed evidence?}
Because the shared package already provides 96 video frames, multiview tool images, and execution logs, extra queries help only if they surface new information that actually reaches the final report. In a development probe branching from identical early drafts, an active-evidence branch (permitted to request extra images) and a fixed-evidence branch achieved identical MAIN and LOCAL coverage across both repetitions. Active queries surfaced minor local details without adding matched reference events, and in one repetition retained an unsupported claim that the fixed branch properly qualified. This probe points to a practical requirement: a useful new observation must survive the later summaries and checks to improve the final report. We therefore selected fixed evidence for this study, noting that active acquisition may prove more valuable for sparse recordings or rapid physical events.

Overall, this development cycle applies diagnosis to improve diagnosis itself by inspecting failed reports, revising general workflow rules, and selecting configurations on held-out tasks under human direction and agent assistance.

\begin{table}[htbp]
\centering\small
\caption{Configuration selection on 24 failures from 15 validation tasks unseen during development (disjoint from the 193-execution formal test).}
\label{tab:selection}
\begin{tabular}{lrr}\toprule
Fixed-evidence candidate & MAIN (\%) & LOCAL (\%)\\\midrule
V2.1 (selected) & \textbf{92.17} & \textbf{97.50}\\
V2.2 & 90.89 & 90.83\\\bottomrule
\end{tabular}
\end{table}

\section{Verification Records and Accounting}
\label{app:additional}
\subsection{What L4 changes}
\label{app:l4}
L4 upgrades four LOCAL event descriptions to \texttt{FULL} while leaving MAIN labels unchanged: in C033, it adds post-loading shifts in robot base height and orientation; in C137, it links an initial backward motion to closer navigation, a new viewpoint, and retries; in C207, it distinguishes a burner that first appears dark from its later blue appearance; and in C225, it adds the inward motion of the loaded rack and both dishes. The first three move from \texttt{PARTIAL} to \texttt{FULL}, and C225 moves from \texttt{MISSING} to \texttt{FULL}.

L4 also eliminates unsupported definite claims in five trajectories (C056, C058, C067, C103, and C285), leaving three unsupported-claim cases (C009, C049, and C216) and the three key factual-error cases unchanged. Released logs record each original statement, the audited evidence, and the revision. In C285, for instance, L4 revises the claim to separate feedback delivered to the planner from feedback the planner explicitly acknowledged, without altering the physical event narrative.

\subsection{Earlier qualitative study}
\label{app:history}
An earlier qualitative study of 13 paired cases across 12 tasks also surfaced concrete patterns of added event detail and self-correction (such as the E03 water-stream correction and the Q32 planner-retry explanation). These historical cases informed workflow design and remain in the development archive, completely separate from the 193-execution formal test.

\subsection{Detailed computation accounting}
\label{app:computation}

The complete diagnostic comparison and evaluation consumed 2,055,018,551 recorded tokens, or 10.648 million per evaluated trajectory across all methods, reference construction, primary and repeat reviews, and recorded failed requests. This total includes the earlier V1 comparator and the evaluation machinery. Accepted robot data collection used a separate 228,190,177 tokens.

These figures sum the last cumulative usage receipt for each distinct model session; 88 failed sessions lack receipts and their consumption remains unknown. Totals exclude orchestration overhead and certain collection infrastructure failures. Cached input is a subset of input, and reasoning is a subset of output; neither is counted twice. Token totals measure recorded computation, with no conversion to a monetary price or wall-clock duration. The previously reported 43-fold active-workflow/REFLECT ratio belongs to the earlier 48-execution development study. The formal cost ledger and the script that reproduces Table~\ref{tab:cost} accompany this release.

\section{Exploratory Robot Interventions}
\label{app:interventions}
To probe how diagnoses translate into robot control, we ran three small-scale interventions with frozen policy weights, logging the intended instruction, the planner's actual choice, and the instruction received by the VLA (Table~\ref{tab:interfacesummary}).

\begin{table}[htbp]
\centering\footnotesize\setlength{\tabcolsep}{3pt}\renewcommand{\arraystretch}{1.16}
\caption{\textbf{Robot tests of three changes suggested by diagnosis.} Completion counts below refer to robot tasks and requested object placements.}
\label{tab:interfacesummary}
\begin{tabularx}{\linewidth}{@{}>{\raggedright\arraybackslash}p{1.65cm}>{\raggedright\arraybackslash}p{1.15cm}>{\raggedright\arraybackslash}X@{}}
\toprule
What we changed & Test size & What happened \\
\midrule
Check progress before retrying & 24 runs, 12 pairs & The planner tried different recovery actions. Completed tasks: 5/12 with the original instruction and 6/12 with the modified instruction. \\\addlinespace[6pt]
Allow requests for the remaining goal & 8 runs & The planner never used the option. All 106 VLA calls sent the full task description. \\\addlinespace[6pt]
Give the VLA a subtask instruction & 8 short runs, 4 pairs & The first action changed in all four pairs. Completed requested object placements: 0/4 with either instruction. \\\addlinespace[6pt]
\bottomrule
\end{tabularx}
\end{table}

\paragraph{Requiring progress checks before retries.}
We revised the planner prompt to require stating what remains unfinished before invoking the VLA again (prompts in \texttt{baseline\_rules.txt} and \texttt{treatment\_rules.txt}). Across 12 paired runs, the baseline completed 5/12 tasks and the revised prompt completed 6/12, though several pairs diverged before the new rule triggered. In four follow-up pairs, each condition succeeded once, with the treatment-only success starting from a different recorded state. In \emph{MakeIceLemonade/s3}, the revised planner returned to the bowl, attempted to release or reposition the object, navigated, and received lemon-grasp feedback, yet still left the lemon unplaced.

\paragraph{Allowing remaining-goal requests.}
We added an optional \texttt{rg} field letting the planner send a remaining-goal instruction, provided it supplied completed and remaining facts, task quotations, and visual evidence for each object. Both conditions retained the standing full-task rule (``Never shorten, paraphrase, or replace it with an atomic sub-task'') with matched entry and history-reset rules (prompts and schemas in \texttt{anc/}). Across eight episodes (1/4 vs.\ 0/4 task completions), all 106 VLA calls defaulted to the full task description and the planner never invoked \texttt{rg}. In this setup, the prompt reinforced the full-task default and required extra evidence to use \texttt{rg}. Evaluating the interface therefore also means checking the instructions and effort required to invoke each option.

\paragraph{Sending local instructions directly to the VLA.}
Starting from matched simulator states across four pairs (\emph{MakeIceLemonade} seeds 2--3 and \emph{PortionHotDogs} seeds 3--4), we compared full task descriptions against local-goal instructions with identical non-language input arrays at step one, reset VLA history, and fixed inference seeds (40 predictions / 320 action steps per rollout). Although the first predicted action changed in all four pairs, all eight rollouts failed to complete the requested placement. In both \emph{PortionHotDogs} seed-4 runs, the robot placed a bun onto a plate despite the local instruction requesting sausage. While the VLA reacts to language changes, RLDX-1 was trained on full task descriptions, which may limit its ability to execute local-goal instructions~\citep{rldxrecipe}.

Overall, turning a diagnosis into better robot behavior requires three links: the planner must adopt the change, the intended instruction must reach the policy, and the policy must execute it effectively. These exploratory tests expose friction at each link, motivating future evaluations of diagnosis-guided edits from matched robot states.

\section{Reproducibility Materials}
\label{app:materials}
The project repository is \url{https://github.com/hesd10/trajectory-diagnosis}.

The arXiv ancillary directory \texttt{quant193/} contains per-event judgments, execution- and task-level scores, ID/OOD and task-category tables, repeat-review disagreements, L4 revisions, task assignments, and exact diagnosis and evaluation prompts. Across the four generation paths (including the earlier V1 workflow), the formal release archives 772 runs and 965 scored outputs (including both pre-L4 and post-L4 reports). Its table-building script reproduces all reported task-equal scores and differences. In machine-readable files, our final method is named \texttt{v21\_fixed\_post} and its pre-L4 output \texttt{v21\_fixed\_pre}, alongside earlier V1 records.

Case directories provide original report excerpts, images, source identifiers, and file hashes, while \texttt{development/} and \texttt{quant48/} archive earlier experiments and human-reference checks. Together, these files trace the paper's tables and figures to their sources. The release includes the verified REFLECT prompt module and assembled instructions. Re-running model inference requires the archived execution data and a compatible service runtime.

\end{document}